\documentclass[10pt]{article}
\usepackage[preprint]{tmlr}
\usepackage{amsmath,amssymb}
\usepackage{booktabs}
\usepackage{tabularx}
\usepackage{array}
\usepackage{graphicx}
\usepackage{xcolor}
\usepackage{url}
\usepackage[colorlinks=true,linkcolor=blue!50!black,citecolor=blue!50!black,urlcolor=blue!50!black]{hyperref}

\newcommand{\gei}{GEI}

\title{Godwit: Burning Model Weights for KV Cache\\During a Single Generation}

\author{\name Hossein Jamali\textsuperscript{$\ast\dagger\ddagger$} \email hjamali@unr.edu\\
        \addr \textsuperscript{$\ast$}School of Computing, Electrical, and Biomedical Engineering,
        University of Nevada, Reno, NV, USA\\
        \textsuperscript{$\dagger$}Institute for Neuroscience, University of Nevada, Reno, NV, USA\\
        \textsuperscript{$\ddagger$}Corresponding author
        \AND
        \name Frederick C. Harris, Jr.\textsuperscript{$\ast$} \email fred.harris@unr.edu\\
        \addr \textsuperscript{$\ast$}School of Computing, Electrical, and Biomedical Engineering,
        University of Nevada, Reno, NV, USA}

\begin{document}
\maketitle
\begin{abstract}
A language model that holds its weights fixed has a hard horizon: once the
weights $W$ and the growing key-value (KV) cache fill the device memory $M$,
generation stops. We study \emph{Godwit Endurance Inference} (\gei{}), in which a
model with nested sub-configurations burns its own weights \emph{during} a
single generation, downward only, and hands the freed memory to the KV cache.
We formulate the problem as finite-horizon control under the constraint
$W(c_t)+K_t\le M$ with irreversible burning, solved by a dynamic-programming
burn schedule, and measure the three conditions the method depends on.
\emph{When burning can help:} the context memory a task accumulates must be
comparable to the burnable weight budget; on current trained-nesting
checkpoints this holds under batched serving rather than for a single
sequence. \emph{What a framework must provide:} each burn level must be one
allocation shared with no kept weight, and the cache must grow without
recopying; without these, the allocator reports the burn while the cache gains
little or nothing. \emph{Whether the cache survives a switch:} on Gemma~3n~E4B,
a small configuration reading a cache written by its large parent shows a
measurable distribution shift but no detected accuracy cost, from a 184-token to
a 16k-token foreign cache, mid-answer and, in a pre-registered worst case, from
the first token. Burning extends the horizon as its arithmetic says: by exactly
the predicted 36{,}864 tokens on Qwen3-8B at batch~1, and, on the
trained-nesting Gemma~3n~E4B at batch~16 in a pre-registered run, by 19{,}455
tokens per sequence, within one token of the registered prediction, reaching
exactly the small configuration's own horizon.
Recomputing the cache after a switch reproduces the small configuration bitwise,
so the shock of reusing the parent's cache is measured against an exact zero.
Four analyses were pre-specified before their data existed. At equal memory, burning outperforms KV-cache eviction once the prompt is
several times the eviction budget: on 4k-token prompts \gei{} solves 62\% of
problems against 36\% for SnapKV and 0\% for StreamingLLM, and on 16k-token
prompts 40\% against 6\% and 0\%.
\end{abstract}

\section{Introduction}

\begin{figure}[t]
\centering
\includegraphics[width=\linewidth]{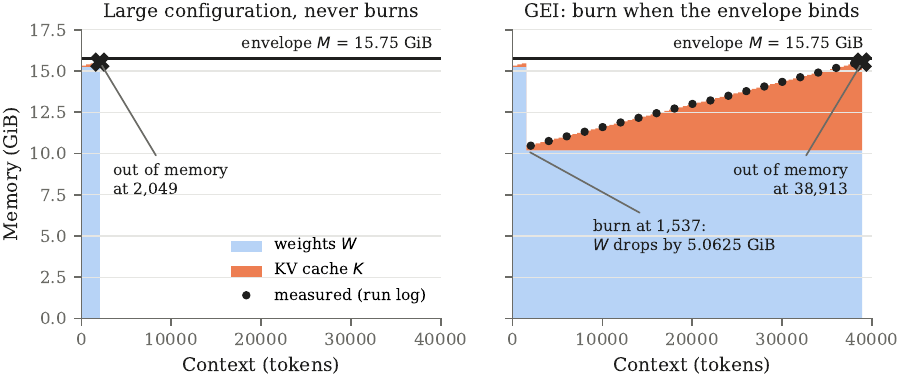}
\caption{The mechanism, on the measured Qwen3-8B runs at batch~1. Both panels
share the same ceiling, the memory envelope $M=15.75$\,GiB. Left: the large
configuration never burns; its weights $W$ stay fixed and the KV cache $K$ runs
out of room at a 2{,}049-token context. Right: \gei{} burns at 1{,}537 tokens;
the step down in $W$, 5.0625\,GiB, is the room the extra context grows into, up
to 38{,}913 tokens. Dots: cache size measured in the run logs every 2{,}000
tokens; the curves follow the block cache's 512-token rows, which reproduce every
logged point. The gap below $M$ is allocator overhead and per-step transients.}\label{fig:mechanism}
\end{figure}

A fixed model running a long task inside fixed memory $M$ fails at a
predictable point. Its weights $W$ never shrink, and the KV cache grows by
$\kappa$ bytes per token, so the task fails at $T=(M-W)/\kappa$. If the
model could give up part of its weights while it runs, the same memory would
hold a longer context (Figure~\ref{fig:mechanism}). A nested family of configurations, smaller ones
contained in larger ones as in MatFormer~\citep{devvrit2024matformer} and
Nemotron Elastic~\citep{taghibakhshi2025nemotron}, makes this possible:
walking $W$ down the family extends the reachable horizon to
$(M-W_{\min})/\kappa$.

The central problem is therefore how a model can keep generating once a fixed
memory budget is exhausted, without discarding the context its task depends on.
\gei{} is inspired by the Bar-tailed Godwit (\emph{Limosa lapponica}), a
shorebird that faces a problem of the same form on its non-stop trans-Pacific
migration: a fixed carrying capacity, a flight of uncertain length, and no
opportunity to refuel on the way. To turn this inspiration into a design, we
first conducted an in-depth review of the primary literature on the species'
endurance physiology, covering pre-departure organ reduction, fuel deposition,
in-flight fuel use, water balance, departure decisions and recovery after
arrival, and graded each mechanism by whether it has been measured in godwits
directly or only in related species. Section~\ref{sec:formulation} states which
of these mechanisms \gei{} adopts and how.

Two behaviours of the godwit shaped \gei{} most directly: it burns its own body tissue
in flight and decides before departure whether an 11{,}000\,km non-stop
crossing is possible~\citep{gill2005crossing,gill2009extreme}; the verb
``burning'' follows \citet{pennycuick2003burning}. The analogy motivates the
design, and Appendix~\ref{app:godwit} maps each component to the mechanism that
suggested it; every claim in this paper rests on measurements of the model.

Whether \gei{} works in practice depends on three questions that the
formulation alone cannot answer, and we measure each.

\paragraph{Contributions.}
\begin{enumerate}
  \item \textbf{Range-gain measurements}: on Qwen3-8B at batch~1,
    $+36{,}864$ tokens, exactly $\Delta W/\kappa$; on the trained-nesting
    Gemma~3n at batch~16, in a pre-registered run, $+19{,}455$ tokens per
    sequence. In both, the burned run reaches the same horizon as a run small
    from the start (Section~\ref{sec:range}).
  \item \textbf{Two framework requirements, measured}: per-burn-level weight
    buffers, and a cache that grows without recopying. Without the first, a
    correct drop in allocated memory came with no cache gain beyond not
    burning at all (Section~\ref{sec:framework}).
  \item \textbf{Evidence that the cache survives a downward switch}, from a pilot, a
    length sweep to 16k foreign tokens and a pre-registered worst case in which
    the small model generates every token from a cache it did not write. The
    recompute path matches the small model bitwise, giving an exact zero
    against which the reuse shock is measured (Section~\ref{sec:cache}).
  \item \textbf{A pre-specified comparison with KV-cache eviction at equal
    memory}: on 4k- and 16k-token prompts, burning outperforms both
    StreamingLLM and SnapKV, by 26 to 62 points, because eviction must discard
    the task's own tokens while burning keeps the whole context. On short
    overflows eviction is the better tool, which locates the crossover between
    the two mechanisms that the \gei{} controller chooses between
    (Section~\ref{sec:evict}).
  \item \textbf{A scoping criterion}: burning helps memory only when the context
    memory a task accumulates, $\kappa T$, is comparable to the burnable weight
    budget $\Delta W$. A survey of published configs shows that on current
    checkpoints with trained nesting the criterion binds under batched serving
    rather than for a single sequence (Section~\ref{sec:when}).
  \item \textbf{A formulation} of in-generation weight burning as constrained
    control, the framework the measurements sit in: a shared envelope
    $W(c_t)+K_t\le M$, irreversible burning, an exact dynamic program for the
    burn schedule over a task of unknown length, and a launch-time go/no-go
    check, implemented and unit-tested (Section~\ref{sec:formulation}).
  \item \textbf{Code} (Apache-2.0): the elastic backend, the block-allocated
    cache, every experiment script and its record.
\end{enumerate}

\paragraph{Design of the evidence.} Our scoping criterion
(Section~\ref{sec:when}) decides where the range gain can be shown. A model whose
cache binds for a single sequence has no trained nesting, while a checkpoint with
trained nesting has a cache small enough that memory binds only when many
sequences share the device. We therefore measure the range gain in both regimes:
on Qwen3-8B at batch~1, where a single sequence's cache binds, and
on the trained-nesting Gemma~3n~E4B at batch~16, in a pre-registered run. Quality
after a burn is measured on Gemma~3n (Section~\ref{sec:cache}), and compared
with KV-cache eviction under the same envelope (Section~\ref{sec:evict});
limitations are collected in Section~\ref{sec:limits}.

\section{Formulation}\label{sec:formulation}

\paragraph{Godwit mechanisms adopted.} From the review,
we retained seven mechanisms and translated each into a component of \gei{}
(Table~\ref{tab:godwit}, Appendix~\ref{app:godwit}). Tissue lost from organs in
flight as the bird lightens~\citep{battley2000organ,pennycuick2003burning}
becomes in-generation weight burning, and the absence of regrowth in flight
becomes the irreversibility constraint $c_{t+1}\subseteq c_t$. Shrinkage of the
gut, liver and kidneys before departure~\citep{piersma1998guts} becomes a leaner
starting configuration, and departure only when fuel and winds make the crossing
feasible~\citep{gill2005crossing,gill2014wind,conklin2011wind} becomes a
go/no-go launch check. The greater loss of digestive organs than of flight
muscle~\citep{battley2000organ} sets the burn order; the shift towards protein
use under dehydration~\citep{gerson2011humidity} becomes a switch between
burning weights and trimming context; and gut regrowth after
arrival~\citep{piersma1999refuel} becomes a restorable reload of the burned
weights. The biology was used only to select and order these components: each
is defined formally below, and burning, irreversibility and the reload are
tested in the experiments.

\paragraph{Setting.} A nested family $c_1\supset c_2\supset\dots\supset c_K$ has
weight memory $W(c_k)$ decreasing in $k$ and a per-token quality $q(c_k)$. A
device has memory $M$, of which a reserve is held back for activations and the
allocator, and optionally an energy budget $E$. The task needs $T$ tokens, where
$T$ is random and unknown at launch.

\paragraph{Envelope.} With $B$ sequences decoding in lockstep and sharing one
copy of the weights, the context memory after $t$ steps is
\begin{equation}
  K_t = B\,(K_0 + \kappa\,t),
\end{equation}
where $K_0$ is the prompt cache and $\kappa$ the bytes one sequence adds per
token. The envelope must hold at every step, and burning is irreversible within
a task:
\begin{equation}
  W(c_t) + K_t \le M - \text{reserve}, \qquad c_{t+1}\subseteq c_t .
\end{equation}
Decoding is memory-bandwidth bound, so energy per step is modelled as
$e_t\approx\alpha\,(W(c_t)+K_t)$.

\paragraph{Burn schedule.} Time is divided into segments of $S$ tokens. A
schedule is a non-decreasing configuration index $k(s)$ per segment, chosen to
maximise
\begin{equation}
  J=\sum_s P(T\ \text{ends in}\ s)\,\mathbf{1}\{\text{feasible through } s\}
   -\lambda\sum_s P(T\ge s)\,\bigl(q_{\max}-q(c_{k(s)})\bigr)\,w_s ,
\end{equation}
the probability of finishing, minus the quality paid for burning early,
weighted by the chance the task is still running. The objective is
separable over segments, so it is solved exactly by backward dynamic
programming over (segment, configuration, energy bucket), allowing only
transitions $k\to k'\ge k$. A reactive policy, burning only when memory runs
out, is implemented as the ablation baseline.

\paragraph{Launch check.} Before the first token, the schedule is solved from
each possible starting configuration, largest first. The task launches from the
first start whose planned success probability reaches a threshold $\tau$, and
is declined if none does.

\paragraph{Status.} The envelope, the dynamic program, the launch check, the
in-flight controller and the length prior are specified and implemented, and
unit-tested on CPU against a mock backend. The controller decides between
burning weights and trimming context according to which constraint binds; the
trimming branch records its decision, and Section~\ref{sec:evict} measures
where each side of that decision wins. The experiments below test the mechanism
the schedule relies on: that burning frees usable memory and that the cache
survives a switch. Evaluating the scheduling policy itself is left to future
work (Section~\ref{sec:limits}).

\section{When burning helps}\label{sec:when}

\gei{} frees weight memory so the context can grow into it. That matters only if
the context would otherwise run out of room:
\begin{quote}
\emph{\gei{}'s memory benefit requires $\kappa T$, the context memory a task
accumulates, to be comparable to or larger than $\Delta W$, the burnable weight
budget. When $\Delta W\gg\kappa T_{\max}$, memory never binds and only the
energy benefit remains.}
\end{quote}
Here $\kappa$ counts only cache that keeps growing: in a dense
grouped-query model every layer contributes; with KV sharing and sliding
windows only full-attention layers that write their own KV grow; in hybrid
Mamba or linear-attention models only softmax-attention layers grow.

For a single sequence, Gemma~3n~E4B falls below the criterion
(Table~\ref{tab:criterion}). Only layers 0--19
write KV, because layers 20--34 reuse earlier caches, and of those only the four
full-attention layers grow, so $\kappa=2\times4\times2\times256\times2\,\text{B}
=8$\,KiB. Burning frees about $9\times$ the most cache a single sequence
can ever use. Qwen3-4B passes, with
$\kappa=2\times36\times8\times128\times2\,\text{B}=147{,}456\,\text{B}$, but its
nesting is untrained.

\begin{table}[!ht]
\centering\small
\caption{The criterion on two models. $\kappa$ per sequence, bf16.}\label{tab:criterion}
\begin{tabular}{lrr}
\toprule
& Gemma 3n E4B & Qwen3-4B \\
\midrule
$\kappa$ (bytes per token) & 8\,KiB & 144\,KiB \\
$T_{\max}$ (tokens) & 32{,}768 & 40{,}960 \\
$\kappa T_{\max}$ (+ fixed sliding-window KV) & 0.27\,GiB & 5.63\,GiB \\
$\Delta W$ & 2.34\,GiB (layers 10--34) & 2.50\,GiB (hypothetical, untrained) \\
$\kappa T_{\max}/\Delta W$ & \textbf{0.11} & \textbf{2.25} \\
Trained nesting & yes & no \\
\bottomrule
\end{tabular}
\end{table}

The pattern holds across current nested checkpoints. For a single sequence,
every checkpoint with trained nesting that we surveyed sits below the criterion:
Gemma~3n~E4B at 0.11, Star Elastic 30B$\to$12B at 0.045 (from model-card
parameter counts), Nemotron-Elastic 12B$\to$6B at about 0.18 (estimated, config
gated) and a third-party MatFormer at most 0.22. The reason is
architectural: the models that ship with nesting are those built for small
caches (KV sharing, sliding windows, fixed-size Mamba state), while the models
with large $\kappa$ are not nested. On current nested checkpoints,
\gei{}'s memory benefit therefore appears under batched serving: $B$ concurrent sequences scale $\kappa$ by $B$,
and Gemma~3n reaches the criterion at full context once $B\ge9$.

\section{What framework support requires}\label{sec:framework}

Burning must free memory that the cache can actually claim. A drop in the
allocator's \texttt{memory\_\allowbreak allocated()} count is not enough evidence: bytes can leave
the allocated count and still be unusable for a new allocation. All
measurements in this section fill the GPU with ballast so that any extra cache
can come only from burned weights, and count what the cache gains.

\paragraph{Weights must be split at load.} On Qwen3-8B~\citep{qwen3} (FFN
width 12{,}288$\to$6{,}144 in all 36 layers, 5.0625\,GiB expected), every layout
freed exactly the expected bytes, but they differed in what the cache could use
(Table~\ref{tab:layouts}). Slicing a view frees nothing, because the view
keeps the original storage alive. Cloning the kept slice at switch time strands
2--9\% of the freed memory in partly used allocator segments. Storing kept and
droppable parts as separate tensors from load time turns burning into a plain
free, with no copy and no transient.

\begin{table}[!ht]
\centering\small
\caption{KV capacity gained per byte freed, by weight layout (Qwen3-8B,
RTX 4090).}\label{tab:layouts}
\begin{tabular}{llr}
\toprule
Layout & KV layout & Gain / freed \\
\midrule
View (slice, no copy) & -- & 0\% \\
Clone at switch & pages or contiguous & 97.8--98.9\% \\
Clone at switch, \texttt{expandable\_segments} & pages or contiguous & 91.0--91.2\% \\
Split at load & pages or contiguous & 99.9--100.1\% \\
\bottomrule
\end{tabular}
\end{table}

\begin{figure}[!ht]
\centering
\includegraphics[width=\linewidth]{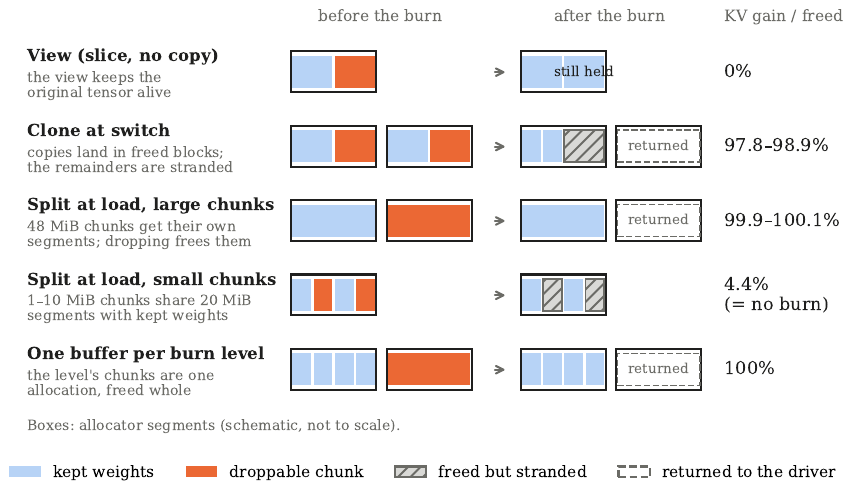}
\caption{Allocator segments before and after a burn under each weight layout
(schematic, not to scale), with the measured KV capacity gained per byte freed.
A view keeps the original tensor alive. Cloning at switch time places the kept
copies in blocks freed by earlier layers, stranding the remainders in partly used
segments. Split at load frees whole segments when chunks are large enough to get
their own, but small chunks share segments with kept weights; one buffer per
burn level makes every freed byte a whole allocation that returns to the driver.
Data: Table~\ref{tab:layouts} and Section~\ref{sec:framework}.}\label{fig:layouts}
\end{figure}

\paragraph{Requirement 1: one allocation per burn level.} Split at load is not
sufficient when chunks are small. With each droppable chunk its own tensor, at
36 layers with 2\,MiB chunks, the drop in allocated memory was exact, yet
burning gave 4.4\% of the freed bytes as cache, the same as not burning at
all. PyTorch's caching allocator packs allocations of 1--10\,MiB into
shared 20\,MiB segments, so freed chunks leave holes next to kept weights that
never return to the driver. Packing each burn level into one buffer, with chunk
weights as views of it, made 100\% of the freed bytes claimable at every chunk
size tested (0.5--24\,MiB). Unpacked, 0.5\,MiB and 24\,MiB chunks happened to
work and 2\,MiB and 8\,MiB did not, so a model's chunk size alone decides
whether an unpacked implementation fails silently (Figure~\ref{fig:layouts}).

\paragraph{Requirement 2: a cache that grows without recopying.} A cache that
grows by concatenation, as HF's \texttt{DynamicCache} does, cannot hand the cache
every freed byte, and the cost depends on scale. We give a lower bound and its
mechanism, derived from the first measurements and then tested in advance on
Gemma~3n.

\emph{The mechanism.} Each step, concatenation allocates a layer's new K and V
while the old ones are still live, so one layer's worth of cache is always in
flight. With $n$ KV-writing layers this one-layer copy transient costs about a
$1/n$ share of the cache, and that is the lower bound. It is only
one component of the loss. Other transients add to it: per-step activations and
attention scratch, \texttt{repeat\_kv} copies when an attention mask is passed,
and fragmentation, because old cache tensors are not reused as the cache
grows. On Qwen3-8B at batch 8, for example, the allocator held 1.9\,GiB
reserved but unused for a 1.2\,GiB cache at a 1{,}024-token context.
Those additional transients are largely set by the per-step working set rather
than by the freed budget, so they shrink relative to freed memory as scale
grows: a few MiB matter against a 192\,MiB toy budget, not against gigabytes
freed.

\emph{Where it fits.} On Qwen3-8B at batch~1 (36 KV-writing layers, 5.06\,GiB
freed), the copying cache converted 97.2\% of the freed memory, 70 of 72 rows, a
shortfall of 1{,}024 of 36{,}864 tokens, or 2.8\%. The one-layer share is
$1/36=2.78\%$, and the in-flight copy of one layer at that length,
155{,}193{,}344\,B, matches the 150{,}994{,}944\,B shortfall: at this scale
the bound is attained, because the other transients are negligible next to the
freed memory.

\emph{Tested in advance.} On Gemma~3n at batch~16, with four equal full-attention
KV layers, the bound was registered before the data: the copying cache should
reach at most $0.8\times$ the block cache's horizon. It reached $0.650\times$
(Section~\ref{sec:range}), so the bound held, and as on the toy shapes
the other transients added to the one-layer copy.

\emph{Where it does not fit.} On toy shapes at batch 64 with 192--216\,MiB freed, the
bound alone would allow up to 97.2\% conversion with 36 KV-writing layers and
75\% with 4, but the copying cache reached only 72.2\% and 49.0\%. There
the freed budget is small and the batch of 64 multiplies the per-step working
set, so the other transients and fragmentation are comparable to the freed
memory and dominate the loss.

Our block-allocated cache is a minimal paged cache in the sense of
PagedAttention~\citep{kwon2023pagedattention}, built to satisfy this requirement
inside an HF-based pipeline: it appends fixed-size blocks, never moves existing
ones, and runs attention over the blocks where they lie. It differs from vLLM's
paged cache in one respect that matters here: its blocks are drawn from the
allocator on demand rather than from a pool sized at startup, which is what lets
memory released by burned weights become cache. It avoids the copy and its
fragmentation: it converted 100.0\% and
94.3\% on the same toy shapes and 100\% on Qwen3-8B. Its
attention runs block by block with an online softmax and is exact: batched,
across a mid-generation switch, it reproduces per-sequence decoding token for
token, with log-probability differences around $5\times10^{-7}$.

Stock serving stacks meet neither requirement: vLLM~\citep{kwon2023pagedattention} pages its KV cache but loads
weights as fixed tensors and sizes its block pool once at startup, so
freed weight memory never reaches it. Star Elastic's model card~\citep{nvidia2026elasticcard}
says in-generation switching ``currently requires a custom inference path''
with native vLLM integration in progress. For burning downward
and handing memory to the cache, we identify these two requirements as the
concrete content of that support.

\section{Range gain}\label{sec:range}

We measured how far burning extends a generation under a fixed envelope, first
on Qwen3-8B at batch~1 with the block cache. Its small configuration, a
prefix of a dense FFN, is a research stand-in rather than a released sub-model,
so this run measures horizon and memory; quality is measured in
Section~\ref{sec:cache}.

\paragraph{Prediction.} With $\kappa=147{,}456$\,B per token and
$\Delta W=5{,}435{,}817{,}984$\,B, burning should add $\Delta W/\kappa=36{,}864$
tokens, exactly 72 cache rows of 512 tokens. The prediction is
analytic: it follows from $\kappa$ and $\Delta W$, both computable from the model
configuration, so any reader can recompute it from the values above;
Appendix~\ref{app:provenance} documents when it was stated.

\paragraph{Setup.} The envelope is an allocator cap of $M=15.75$\,GiB
(16{,}911{,}433{,}728\,B), covering weights, cache, activations, transients and
fragmentation; the CUDA context is outside it. Each condition runs in
its own process until out of memory, decoding greedily and ignoring
end-of-sequence. The burned run burns when a probe shows the next allocation
would not fit.

\begin{figure}[!ht]
\centering
\includegraphics[width=\linewidth]{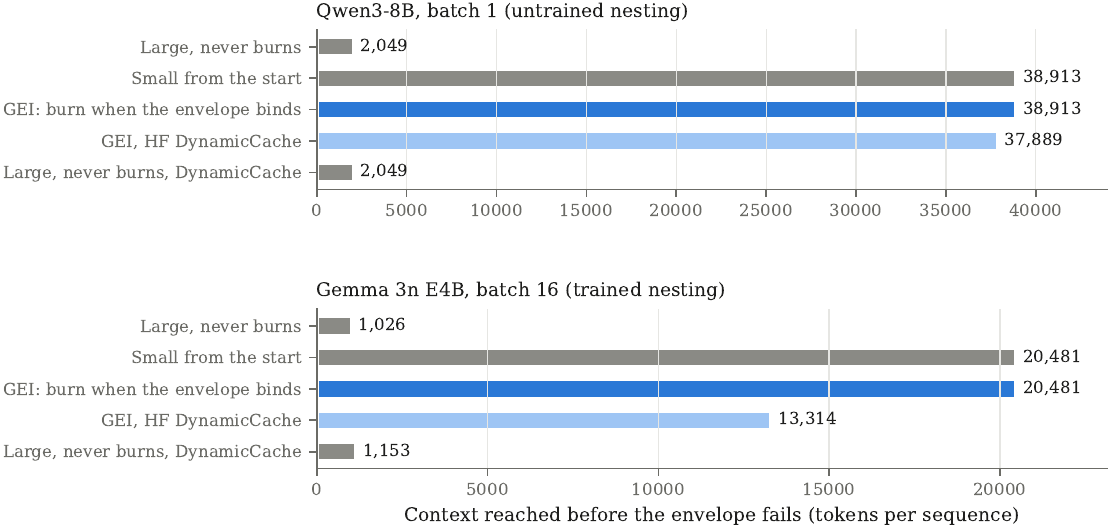}
\caption{Context reached before the memory envelope fails, per sequence. Top:
Qwen3-8B at batch 1. Bottom: Gemma 3n E4B at batch 16
(trained nesting, pre-registered). In both, the burned run reaches exactly the
horizon of running small from the start, while the large configuration that
never burns fails early. Lighter bar: the same burn with HF's copying cache.}\label{fig:range}
\end{figure}

\paragraph{Result.} The burned run reached \textbf{the same horizon as running
small from the start}, 38{,}913 tokens in both, even though it ran at full
width until a 1{,}537-token context (14-token prompt)
(Table~\ref{tab:range}, Figure~\ref{fig:range}). Against the
large configuration that never burns, the gain is $38{,}913-2{,}049=36{,}864$
tokens, exactly $\Delta W/\kappa$. The burn freed exactly
5{,}435{,}817{,}984\,B and took 80\,ms. The row arithmetic predicts each
endpoint: the large configuration fits four 512-token rows (4.97 available),
and after the burn 72 more rows fit (72.97 available), for 76 rows in
total. With the copying cache the same burn gained 35{,}840 tokens,
1{,}024 fewer (Section~\ref{sec:framework}).

\begin{table}[!ht]
\centering\small
\caption{Range gain on Qwen3-8B, batch 1. Context reached before the envelope
failed.}\label{tab:range}
\begin{tabular}{lrrr}
\toprule
Condition & Context at OOM & Gain & Wall-clock \\
\midrule
\textbf{Burn when the envelope binds (\gei{})} & \textbf{38{,}913} & $+36{,}864$ & 818.1\,s \\
Small configuration from the start & 38{,}913 & & 810.0\,s \\
Large configuration, never burns & 2{,}049 & & 50.0\,s \\
\midrule
\gei{} with HF \texttt{DynamicCache} & 37{,}889 & $+35{,}840$ & 912.2\,s \\
Large, never burns, \texttt{DynamicCache} & 2{,}049 & & 43.8\,s \\
\bottomrule
\end{tabular}
\end{table}

\paragraph{The burn trigger trades quality for safety.} \gei{} must burn before
the step that would run out of memory, since a failure mid-forward leaves the
cache half-updated. The probe asks for the next allocation plus a 64\,MiB margin.
It fired one row early, at a 1{,}537-token context, because the probe needed one
contiguous 142{,}606{,}336\,B block against 148{,}897{,}792\,B of nominal
headroom, a margin within allocator rounding. The cost was 512 tokens
run small that could have run at full width, and zero horizon. With
trained nesting, those tokens are where the quality cost of a cautious trigger
would land.

\paragraph{One run per condition.} Decoding is greedy and the failure point is
fixed by allocation arithmetic, so token counts are deterministic: re-running
two conditions on later code reproduced their horizons to the
token. One run per condition suffices for the horizon claim;
wall-clock differences of a few seconds are not meaningful.

\subsection{On a deployable checkpoint: Gemma~3n at batch 16}\label{sec:range-batched}

\emph{Pre-registered:} model, batch size, envelope, burn margin, conditions and
three predictions were committed before any run under the
registered envelope (Appendix~\ref{app:provenance}). Gemma~3n~E4B has trained nesting but caches only
$\kappa=8$\,KiB per token per sequence, so its memory binds only under batching
(Section~\ref{sec:when}). We ran 16 sequences in lockstep under an allocator cap
of 13.40\,GiB, with the Experiment~1 small configuration and the block
cache. The cache grows by $16\times8$\,KiB per step, one 512-token row
is 64\,MiB, and burning frees $\Delta W=2{,}516{,}582{,}400$\,B, 37.5 rows or
19{,}200 tokens per sequence.

Burning added \textbf{19{,}455 tokens of context per sequence} for each of the 16
sequences, and the burned run reached exactly the horizon of running small from
the start, 20{,}481 tokens (Table~\ref{tab:range-batched},
Figure~\ref{fig:range}). The burn freed exactly 2{,}516{,}582{,}400\,B in
79\,ms.

\begin{table}[!ht]
\centering\small
\caption{Batched range gain on Gemma 3n E4B (trained nesting), batch 16. Context
per sequence reached before the envelope failed. The non-burning baseline gets
further with \texttt{DynamicCache} (1{,}153) than with the block cache (1{,}026)
because the block cache commits memory in 64\,MiB rows of 512 tokens and can
strand nearly a whole row, while \texttt{DynamicCache} grows one token at a time;
each gain is therefore measured against its own cache's baseline.}\label{tab:range-batched}
\begin{tabular}{lrp{0.36\linewidth}}
\toprule
Condition & Context at OOM & Pre-registered prediction \\
\midrule
Large, never burns & 1{,}026 & \\
\textbf{Burn when envelope binds (\gei{})} & \textbf{20{,}481} & P1: gain 18{,}944 or 19{,}456. \emph{Not met} (19{,}455) \\
Small from the start & 20{,}481 & P2: equal to \gei{}. \emph{Met} \\
\gei{}, HF \texttt{DynamicCache} & 13{,}314 & P3: $\le0.8\times$ \gei{}. \emph{Met} ($0.650\times$) \\
Large, never burns, \texttt{DynamicCache} & 1{,}153 & \\
\bottomrule
\end{tabular}
\end{table}

The gain landed within one token of the registered value, 19{,}455 against
19{,}456; under the registered criterion we report the primary prediction as not
met. The registered values assumed that every run fails when its next block row
does not fit. The burned and small runs did, each ending with exactly 40 full
rows, but the large run wrote one token into its third row and then failed on
the next step's per-step transient, about 66\,MiB of logits and activations at
batch~16 (a post-hoc account). Counted in rows the gain is 38, one of
the two predicted counts; counted in tokens as registered, it is 19{,}455.
Either way the measurement lies within one row of the unrounded
$\Delta W/(16\kappa)=19{,}200$.

On this checkpoint the cache matters far more than on Qwen3-8B. With only four
KV-writing full-attention layers, HF's copying cache turned 62.5\% of the burn
into horizon (12{,}161 of 19{,}455 tokens), giving up 7{,}294 tokens per
sequence, against 1{,}024 tokens (2.8\%) on Qwen3-8B.

\section{Does the cache survive a switch?}\label{sec:cache}

After a burn, the small configuration must continue from a KV cache its large
parent wrote. We test this on Gemma~3n~E4B~\citep{gemma3n}, the only surveyed checkpoint whose
trained nesting is FFN-only with shared attention, so that the parent's cache is
shape-compatible with the child's. All runs use the text model in bf16
(it does not fit in fp32), greedy decoding, one seed, and HF's
\texttt{DynamicCache} with SDPA attention, since this measures quality rather
than memory.

\paragraph{The small configuration.} Layers 0--9 use activation sparsity, which
thresholds over all FFN neurons and cannot be split into chunks, so they keep
full width; layers 10--34 are halved (2.34\,GiB freed). This
mix-and-match width pattern lies within Gemma~3n's trained nesting but is not
the released E2B (Section~\ref{sec:limits}).

\paragraph{Conditions.} A: large throughout. B: small throughout. C: switch to
small at a point mid-answer and reuse the cache. D: the same switch, recomputing
the cache with the small model. Answers are GSM8K
problems~\citep{cobbe2021gsm8k}, scored by
their final number.

\subsection{An exact zero}

The measurement rests on one identity. D0, which prefills with the large model
and switches at token 0 with recompute, produced token sequences identical to B
and first-token log-probabilities \emph{bitwise} identical to B's, on all 40
problems checked across four prompt lengths. The KL divergence between
D0 and B at the first token is therefore \textbf{exactly zero}; our KL routine's
own numerical floor is at most $3\times10^{-8}$. Since the same identity
held on short prompts in the pilot (5 of 5), recomputation removed
every trace of the parent on every problem checked, and any nonzero divergence
measured for reuse is caused by the reused cache and nothing else.

\subsection{Pilot}

On the first 100 GSM8K test problems, switching at half of A's own answer
length, C scored 0.85 against B's 0.82 (Table~\ref{tab:pilot}). The
paired difference C$-$B was $+0.03$ [$-0.04$, $+0.10$], ruling out a drop of
more than 4 points; the decision rule's case (1), cache reuse works, held under
both its original interval-overlap form and the paired test.
\emph{Pre-specified:} the decision rule (reuse works / recomputation recovers /
switch-aware training needed) was fixed eight days before any
Gemma data existed (Appendix~\ref{app:provenance}) and was applied as
written; the pilot's protocol and the paired test were chosen afterwards. Reuse did
shift the distribution: the switch-shock KL, measured over the 200 tokens after
the switch against the small model on the same prefix with a fresh cache, was
0.0302 for C against a noise floor of 0.00078 for D, $39\times$
higher. C ran to the 8{,}192-token cap without stopping on 5 problems
where D stopped, and D on 1 where C stopped (sign test $p\approx0.22$).

\begin{table}[!ht]
\centering\small
\caption{Pilot, GSM8K test, $n=100$, switch at half of A's length. Bootstrap
95\% CIs.}\label{tab:pilot}
\begin{tabular}{lcccc}
\toprule
& A: large & B: small & C: reuse & D: recompute \\
\midrule
Accuracy & 0.90 & 0.82 & 0.85 & 0.86 \\
95\% CI & [0.84, 0.95] & [0.74, 0.89] & [0.78, 0.92] & [0.79, 0.93] \\
Switch-shock KL (mean) & -- & -- & 0.0302 & 0.00078 \\
Runaways (hit 8{,}192 cap) & 0 & 5 & 5 & 1 \\
\bottomrule
\end{tabular}
\end{table}

\subsection{Typical case: burn mid-answer, foreign cache up to 16k tokens}

To lengthen the foreign cache, we placed each GSM8K test question at the top of
a prompt, followed by unrelated worked GSM8K training solutions as filler and an
instruction to solve the problem at the top, giving foreign caches of 184, 920,
4{,}022 and 16{,}308 tokens (medians; 50 problems each). The shortest
cell, the pilot's own prompt, reproduced the pilot exactly in all 200
trials.

\begin{figure}[!ht]
\centering
\includegraphics[width=\linewidth]{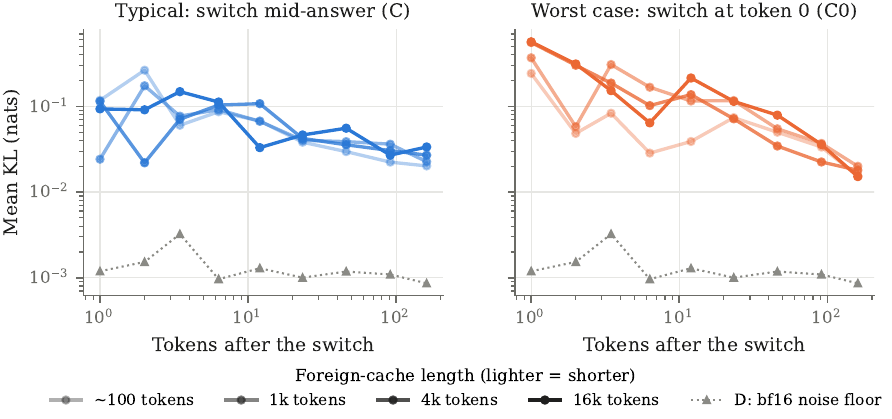}
\caption{Switch-shock KL by token after the switch, mean over problems in
log-spaced bins, one line per foreign-cache length. In both cases the shock is
largest just after the switch and falls toward the floor within about a hundred
tokens; without a bridge (right) it starts higher. Dotted: the bf16 noise floor
of recomputation.}\label{fig:decay}
\end{figure}

\textbf{The shock saturates by about 1k foreign tokens} (Table~\ref{tab:dose}):
it rises from 184 to 920 tokens (paired $+0.0098$ [$-0.0002$, $+0.0195$],
borderline) and is flat from 1k to 16k (paired $+0.0009$ [$-0.014$,
$+0.016$]). \textbf{C never separated from D}: every C$-$D interval
includes zero. Runaways rose with length in every condition, including
the large model that never switches, and C-only against D-only runaways summed
to 4 against 6 over all cells, so the pilot's runaway signal did not grow with
length. The shock is brief, falling to about a quarter of its first-ten-token
value by 100--200 tokens after the switch (Figure~\ref{fig:decay}). The saturation is
consistent with the architecture: only layers 11--19 can hold foreign KV, and of
those only two are full attention, the rest being sliding windows of at most
512 tokens. This last point is derived from the configuration, not
measured.

\begin{table}[!ht]
\centering\small
\caption{Typical case: switch mid-answer, by foreign-cache length. Switch-shock
KL over 200 tokens; paired CIs. $n=50$ per cell.}\label{tab:dose}
\begin{tabular}{rcccc}
\toprule
Foreign cache & KL, C [95\% CI] & KL, D & C $-$ D accuracy [95\% CI] & Runaways A/B/C/D \\
\midrule
184 & 0.0371 [0.0296, 0.0455] & 0.00090 & $+0.04$ [$-0.04$, $+0.12$] & 0/3/2/1 \\
920 & 0.0469 [0.0380, 0.0568] & 0.00169 & $+0.00$ [$-0.12$, $+0.12$] & 1/5/2/2 \\
4{,}022 & 0.0496 [0.0343, 0.0716] & 0.00110 & $+0.02$ [$-0.08$, $+0.12$] & 0/7/1/4 \\
16{,}308 & 0.0478 [0.0356, 0.0618] & 0.00088 & $+0.04$ [$-0.06$, $+0.16$] & 7/7/12/12 \\
\bottomrule
\end{tabular}
\end{table}

Because the large model writes half of every answer before the switch and
restates the question, the small model never needs to retrieve from deep in the
foreign cache. This cell therefore measures the cost of reusing a
16k-token foreign cache relative to recomputing it, not whether a small model can
read deep into one; Section~\ref{sec:worst} removes the bridge.

\subsection{Worst case: burn before the first token}\label{sec:worst}

\emph{Pre-registered:} conditions, measures, failure classes, a weak-baseline
flag and an extension rule were committed before any data
existed (Appendix~\ref{app:provenance}). C0 prefills with the large model and switches to small at token
0, so the small model generates every token from a prompt cache written entirely
by its parent; the comparison is C0 against B, which differ only in who wrote
that cache. Because both condition on identical context at token 0, the
first-token KL$(\text{C0}\,\|\,\text{B})$ is an exact comparison, needing no
teacher forcing, against the exact zero of D0.

\begin{figure}[!ht]
\centering
\includegraphics[width=0.52\linewidth]{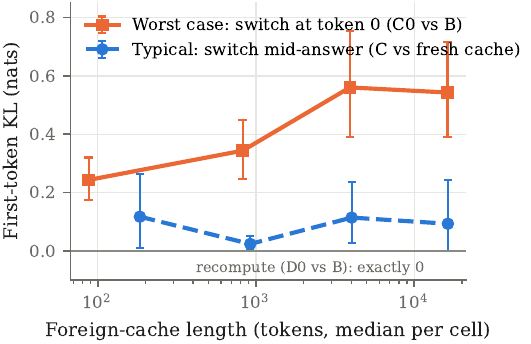}
\caption{First-token switch-shock KL against foreign-cache length, mean with
bootstrap 95\% CI. Both are exact comparisons at identical context. Worst case
(switch at token 0): C0 against B. Typical case (switch mid-answer): C against
the small model with a freshly computed cache. Recomputation gives exactly zero.}\label{fig:shock}
\end{figure}

\textbf{Without a bridge the shock is larger and grows with length, up to about
4k tokens} (Table~\ref{tab:worst}, Figure~\ref{fig:shock}): $+0.30$ [$+0.12$, $+0.49$] from the shortest
to the longest cell, but $-0.02$ [$-0.25$, $+0.22$] from 4k to 16k. It is
2--14 times the first-token shock of the typical case, which was 0.02--0.12 with
no trend in length, and it is brief: mean KL falls from 0.24--0.56 at the first
token to 0.02--0.03 by tokens 50--200
(Figure~\ref{fig:decay}, right). \textbf{It did
not become an accuracy loss}: C0 scored at or above B in every cell, and no
difference was significant. The pre-registered extension rule, to add 50
problems to any adequately powered cell with C0 below B, was not triggered,
because no cell showed C0 below B. The power is limited: at 4k a
C0 deficit of up to about 8 points cannot be excluded, so the finding is no sign
of harm, with every cell leaning toward C0, not the absence of an
effect. At 16k, C0 ran to the cap more often than B (9 against 4
discordant, McNemar $p=0.27$), in the direction of the pilot's runaway signal;
it is the measured risk that most needs more problems.

\begin{table}[!ht]
\centering\small
\caption{Worst case: switch at token 0. First-token KL is exact; accuracy paired;
McNemar's exact test on C0/B discordant pairs. $n=50$ per cell.
$^{\ast}$B solves 13/50, below the pre-registered 20: accuracy comparison not
meaningful.}\label{tab:worst}
\begin{tabular}{rcccc}
\toprule
Foreign cache & KL$(\text{C0}\,\|\,\text{B})$, first token [95\% CI] & B & C0 & C0 $-$ B [95\% CI]; McNemar \\
\midrule
88 & 0.244 [0.174, 0.321] & 0.82 & 0.88 & $+0.06$ [$-0.02$, $+0.16$]; 4 vs 1, $p=0.38$ \\
822 & 0.344 [0.246, 0.450] & 0.72 & 0.76 & $+0.04$ [$-0.08$, $+0.16$]; 5 vs 3, $p=0.73$ \\
3{,}922 & 0.561 [0.390, 0.755] & 0.56 & 0.62 & $+0.06$ [$-0.08$, $+0.20$]; 9 vs 6, $p=0.61$ \\
16{,}206$^{\ast}$ & 0.543 [0.390, 0.716] & 0.26 & 0.40 & $+0.14$ [$-0.02$, $+0.30$]; 12 vs 5, $p=0.14$ \\
\bottomrule
\end{tabular}
\end{table}

Failures were classified by fixed, pre-registered rules; one of them misfired
at long lengths, a deviation from the pre-registration that we report in
Appendix~\ref{app:deviation}.

\paragraph{Two operating regimes.} The typical case, burning mid-answer after
the large model has surfaced what the task needs, is what \gei{} does when
memory binds deep into a long generation. The worst case arises in practice:
a prompt that nearly fills the envelope forces a burn immediately after
prefill, which is exactly C0, as in long-document question answering, large
retrieved contexts and long system prompts. \gei{} therefore operates in
both regimes, and on this task neither showed a detected accuracy cost from
reusing the parent's cache.

\section{Burning against KV eviction at equal memory}\label{sec:evict}

The standard way to fit a long context into fixed memory is to keep the model
and evict part of its KV cache~\citep{zhang2023h2o,xiao2024streamingllm,li2024snapkv}.
\gei{} makes the opposite trade: it keeps the whole cache and gives up weights.
We compare the two directly under the same envelope, in a study whose
conditions, budget, hypotheses and checks were fixed before any eviction code or
data existed (Appendix~\ref{app:provenance}).

\paragraph{Setup.} The budget comes from the deployable envelope of
Section~\ref{sec:range-batched}: at batch~16 under the 13.40\,GiB cap, the large
configuration holds 1{,}026 tokens of context per sequence and \gei{} holds
20{,}481 (Table~\ref{tab:range-batched}). The eviction conditions
therefore keep the large model for every token and cap its growing cache at
$L=1{,}024$ tokens per sequence; \gei{} is C0 of Section~\ref{sec:worst}, which
burns at token 0 and keeps the full prompt cache. On Gemma~3n only the
full-attention layers that write their own cache grow; eviction is applied to
exactly these, and the layers that share their cache read the evicted one. We
use one representative of each main family of eviction policy:
\textbf{StreamingLLM}~\citep{xiao2024streamingllm}, recency-based, keeps 4
attention-sink tokens and the most recent $L-4$; \textbf{SnapKV}~\citep{li2024snapkv},
attention-based, keeps per KV head the prompt positions most attended by the
last 32 prompt tokens (max-pooled with kernel 7), leaving 256 tokens of room for
the answer. Kept entries keep their original positions. Problems, prompts,
cells and decoding are those of Table~\ref{tab:worst}, with the budget the
batched envelope sets applied to each sequence.

\paragraph{Two checks.} The reinstalled software environment reproduced all 30
stored A and C0 records checked (problems 0--4 of each cell) exactly, in text and
token count, so the stored A, B and C0 records are compared as they
are. With the budget removed, both eviction policies reproduced A token
for token on 20 of 20 problems of the 88-token cell, an exact zero for the
eviction code.

\paragraph{Result.} \textbf{Once the prompt is several times the budget, burning
beats eviction by a wide margin} (Table~\ref{tab:evict}). At 4k, \gei{} solves
62\% of problems against 36\% for SnapKV and none for StreamingLLM; at 16k, 40\%
against 6\% and none. The prediction fixed in advance, that \gei{} beats
StreamingLLM at 4k and 16k, is confirmed; against SnapKV no direction was
predicted, and \gei{} is higher in both cells ($p=0.004$ and $p=0.0002$). The
discordant pairs run almost entirely one way: where \gei{} and SnapKV disagree,
\gei{} is right on 16 of 19 problems at 4k and 19 of 21 at 16k.

\begin{table}[!ht]
\centering\footnotesize
\setlength{\tabcolsep}{3pt}
\caption{Burning against KV eviction at equal memory: accuracy on GSM8K problems
0--49, eviction budget $L=1{,}024$ cache tokens per sequence. A, the large model
with its full cache, does not fit the envelope beyond 1{,}026 tokens and is shown
for reference. Paired
differences with bootstrap 95\% CI; discordant pairs (\gei{}-only / eviction-only)
and McNemar's exact test. $n=50$ per cell.}\label{tab:evict}
\begin{tabular}{rcccccc}
\toprule
\begin{tabular}[b]{@{}c@{}}Foreign\\cache\end{tabular} & \begin{tabular}[b]{@{}c@{}}A\\(ref.)\end{tabular} & \begin{tabular}[b]{@{}c@{}}\gei{}\\(C0)\end{tabular} & \begin{tabular}[b]{@{}c@{}}Streaming\\LLM\end{tabular} & SnapKV & \gei{} $-$ StreamingLLM & \gei{} $-$ SnapKV \\
\midrule
822 & 0.84 & 0.76 & 0.80 & 0.92 & $-0.04$ [$-0.20$, $+0.12$]; 7/9, $p=0.80$ & $-0.16$ [$-0.30$, $-0.04$]; 2/10, $p=0.039$ \\
3{,}922 & 0.82 & \textbf{0.62} & 0.00 & 0.36 & $+0.62$ [$+0.48$, $+0.76$]; 31/0, $p<10^{-9}$ & $+0.26$ [$+0.10$, $+0.42$]; 16/3, $p=0.004$ \\
16{,}206 & 0.64 & \textbf{0.40} & 0.00 & 0.06 & $+0.40$ [$+0.26$, $+0.54$]; 20/0, $p<10^{-5}$ & $+0.34$ [$+0.18$, $+0.50$]; 19/2, $p=0.0002$ \\
\bottomrule
\end{tabular}
\end{table}

\paragraph{Why eviction loses: it must discard what the task needs.} The question
opens the prompt, the usual layout for instructions, system prompts and document
question answering. StreamingLLM keeps none of the question's tokens at 4k or
16k; SnapKV, which scores tokens by attention, keeps 77\% of them at 4k and 38\%
at 16k, averaged over layers and KV heads, and at 16k runs to the 8{,}192-token
cap on 16 of 50 problems. \gei{} keeps every token of the prompt by
construction: it pays in weights, which the reuse results of
Section~\ref{sec:worst} show the small configuration can afford, rather than in
context, which the task cannot spare. The advantage of burning grows with the
share of the prompt that eviction would have to discard.

\paragraph{The two mechanisms are complementary.} When the overflow is small,
trimming context is the better tool: at 1k, where SnapKV removes only a small
share of an 822-token foreign cache, it solves 92\% of problems against 76\%
for \gei{}. Small overflows call for trimming context and large ones for
burning weights, and this is the split the \gei{} controller is designed to make:
it chooses between burning and trimming according to which constraint binds
(Section~\ref{sec:formulation}). The measured crossover gives that decision its
first empirical anchor.

\section{Limitations}\label{sec:limits}

Our results should be read within the following scope.

\begin{itemize}
  \item \textbf{Models and configurations.} The cache-survival results are on
    Gemma~3n~E4B and the weight-layout results on Qwen3-8B, whose nesting is
    untrained; the range gain is measured on both. The small Gemma~3n
    configuration keeps layers 0--9 at full width. It differs from the released
    E2B, which also drops five layers and is not supported by our backend, and it
    was not evaluated by the model's authors. Gemma~3n confines foreign KV to two
    full-attention layers beyond the sliding windows; models in which every layer
    keeps full history may behave differently.
  \item \textbf{Task and statistical power.} Quality is measured on GSM8K, with
    filler to lengthen the context; natural long-document and agentic tasks remain
    to be tested. Decoding is greedy with a single seed, so the horizon counts are
    deterministic but the accuracy comparisons are not seed-averaged. With 50
    problems per cell the design detects large effects, and small accuracy costs
    of reuse are not excluded.
  \item \textbf{Eviction comparison.} We compare against two representative
    policies, one recency-based and one attention-based. The budget is the one the
    batch-16 envelope sets per sequence, applied in batch-1 quality runs.
  \item \textbf{Hardware and envelope.} All measurements use one GPU, with the
    envelope imposed as an allocator cap rather than by a smaller device. The
    batched range gain was measured at one batch size, with one prompt repeated
    across the batch.
  \item \textbf{Scheduling policy.} The dynamic program, the launch check and the
    fuel-mix decision are implemented and unit-tested; the experiments evaluate
    the underlying mechanism, not the schedule's decisions or the launch check's
    calibration. Section~\ref{sec:evict} measures the two sides of the fuel-mix
    decision separately, and combining eviction with burning in one generation is
    the natural next step.
\end{itemize}

\section{Related work}\label{sec:related}

\textbf{RAP}~\citep{liu2025rap} prunes FFN and attention blocks under a joint
weights-plus-KV memory budget, choosing one configuration per request, and needs
the length up front; we take from it the shared envelope and
importance ranking. \textbf{PM-KVQ}~\citep{liu2025pmkvq} lowers KV-cache precision
progressively during decoding, so in-generation shrinking exists for the
context, not the weights, and it needs the maximum length in
advance. \textbf{MatFormer}~\citep{devvrit2024matformer}
provides nested sub-models with size fixed per deployment, and \textbf{Nemotron
Elastic}~\citep{taghibakhshi2025nemotron} nests 6B/9B/12B models in one
checkpoint and lists dynamic routing as future work.
\textbf{Star Elastic} (ICML 2026)~\citep{taghibakhshi2026star}, from the same
NVIDIA team as Nemotron Elastic, nests 30B/23B/12B variants and
switches once per request at the thinking/answering boundary, in either direction
(for example, from 23B thinking to 30B answering or from 30B to 23B). Its main
experiments recompute the cache at the switch, its deployment holds memory for the
largest model, and it makes no completion prediction. An appendix experiment transplants the cache of a sub-model to its larger
parent and finds a minimal accuracy drop; in-generation switching still
requires a custom inference path~\citep{nvidia2026elasticcard}.

\textbf{Early exit, adaptive depth and anytime inference} vary the compute spent
per input or per token: CALM exits decoding early when confident
\citep{schuster2022calm}, the Depth-Adaptive Transformer chooses how many layers
each step uses \citep{elbayad2020depth}, LayerSkip trains for early exit and
self-speculative decoding \citep{elhoushi2024layerskip}, and anytime networks such
as MSDNet produce a prediction at any point of a computation budget
\citep{huang2018msdnet}. All of these save computation while keeping every
weight resident; none changes resident weight memory, and none trades it for
context. \gei{} is orthogonal: it changes which weights are resident, once and
irreversibly within a generation, to make room for the cache.

\textbf{Paged KV memory.} PagedAttention \citep{kwon2023pagedattention} stores
the KV cache in fixed-size blocks to remove fragmentation and enable sharing; our
block cache (Section~\ref{sec:framework}) is a minimal instance of that idea,
with blocks allocated on demand so that memory freed by burning can become cache.

\textbf{KV-cache eviction} keeps the model fixed and shrinks the context: H$_2$O
retains heavy-hitter tokens by accumulated attention~\citep{zhang2023h2o},
StreamingLLM keeps a few attention-sink tokens and a recent
window~\citep{xiao2024streamingllm}, and SnapKV selects prompt positions by the
attention of an observation window at the end of the
prompt~\citep{li2024snapkv}. These methods trade context for memory; \gei{}
trades weights for memory and keeps the whole context. Under the same envelope,
burning outperforms StreamingLLM and SnapKV once the prompt is several times the
eviction budget (Section~\ref{sec:evict}), and the two trades are complementary.

\textbf{Position of this work.} \gei{} builds on nested sub-models and differs
from the work above in what it changes during a generation: it \textbf{burns
downward and releases the freed weight memory to the KV cache}. The closest
system, Star Elastic~\citep{taghibakhshi2026star}, switches at the
thinking/answering boundary to trade accuracy against speed, holds memory for the
largest model, and evaluates cache reuse from a smaller to a larger model.
\gei{} switches when the memory envelope binds, reuses the cache from a larger to
a smaller configuration, and turns the freed weights into context. We measure when this helps and what it requires of a framework, and show
that on Gemma~3n~E4B the smaller configuration continues from its parent's
cache with no detected accuracy cost (Section~\ref{sec:cache}).

\section{Conclusion}\label{sec:conclusion}

Under a binding memory envelope, the choice is between finishing with a smaller
model and failing with a larger one. We showed that the first is achievable:
burning yields the horizon its arithmetic predicts, exactly on Qwen3-8B
and to within one cache row on the deployable trained-nesting Gemma~3n, and on
the task tested the small configuration suffers no detected accuracy cost from
continuing on a cache its parent wrote. Under the same envelope, keeping the
context and burning weights outperforms keeping the weights and evicting
context once the prompt is several times the eviction budget, against both a
recency-based and an attention-based policy. We also showed what a framework must
provide for any of this to work, one allocation per burn level and a cache that
grows without recopying, which stock serving stacks do not.

\section*{Broader Impact Statement}

This work makes language-model inference fit longer generations, or more
concurrent ones, into a fixed amount of memory. Like other efficiency methods it
lowers the cost of running these models, for beneficial and harmful uses alike;
it introduces no new model capability. The experiments use a public,
MIT-licensed benchmark of grade-school mathematics problems and publicly
released models, and involve no personal data.

\section*{Artifact statement}

Code and experiment scripts are released under the Apache License 2.0.
The per-trial records and run summaries (every generated answer, prediction
and per-token switch-shock value), from which every statistic and figure in
this paper can be recomputed, and the documentation are released under
CC BY 4.0. The four pre-specified documents are
included with their SHA-256 checksums (Appendix~\ref{app:provenance}). All are
available at \url{https://github.com/Hossein-j/godwit}. Table~\ref{tab:artifacts} lists the third-party datasets and models used, with the
revision of each and the license under which it is used.

\begin{table}[ht]
\centering\small
\caption{Third-party artifacts. Each dataset and model is pinned to the revision
shown, and its license is the one in force at that revision.}\label{tab:artifacts}
\begin{tabularx}{\linewidth}{>{\raggedright\arraybackslash}p{0.40\linewidth}>{\raggedright\arraybackslash}X>{\raggedright\arraybackslash}p{0.24\linewidth}}
\toprule
Artifact & Used for & License \\
\midrule
GSM8K test split~\citep{cobbe2021gsm8k} (\texttt{openai/gsm8k} @ \texttt{740312add8}, \texttt{main}) & questions & MIT \\
GSM8K train split (same revision) & filler for long prompts & MIT \\
Gemma 3n E4B-it~\citep{gemma3n} (\texttt{google/gemma-3n-E4B-it} @ \texttt{c1221e9c62}) & model under test & Gemma Terms of Use~\citep{gemmaterms} \\
Qwen3-8B~\citep{qwen3} (\texttt{Qwen/Qwen3-8B} @ \texttt{b968826d9c}) & weight layouts and range gain at batch~1 & Apache-2.0 \\
\bottomrule
\end{tabularx}
\end{table}

\section*{Acknowledgment}
This material is based in part upon work supported by the National Science Foundation under grant
\mbox{\#OIA-2148788}. Any opinions, findings, and conclusions or recommendations expressed in this material are
those of the authors and do not necessarily reflect the views of the National Science Foundation.

\bibliographystyle{tmlr}
\bibliography{refs}

\appendix
\section{Pre-registration and deviations}\label{app:provenance}

\paragraph{Pre-specified analyses.} Four analyses were fixed before their data
existed; the first three were recorded in the version-control history of the
project. (1) The decision rule of the pilot was fixed on 13 October 2026, before
the pilot's data were collected (21 October); the pilot's protocol was chosen
later. (2) The worst-case protocol, including the extension rule, the 20-problem
threshold for a too-weak baseline and the failure classes, was fixed before its
run. (3) The batched range gain on Gemma~3n, including its envelope, burn margin
and three predictions, was fixed before any run under the registered envelope.
Its primary prediction missed by one token and is reported as not met; the other
two were met. (4) The comparison with KV-cache eviction (Section~\ref{sec:evict}),
including its budget, both policies and their parameters, the hypotheses and the
two checks, was frozen on 18 November 2026 and sent to the co-author before any
eviction data existed. Its directional prediction was confirmed.

The range-gain prediction (Section~\ref{sec:range}) is an advance prediction: the
gain was stated before any run in the working log, and the endpoints after the
fixed-model run but before the burned runs. It has no timestamped public record
before the data, so we do not call it pre-registered; it is analytic and can be
recomputed from tensor shapes. No other analysis was pre-specified.

\paragraph{Verification.} The four pre-specified documents are included in the
public repository with their SHA-256 checksums. Three are byte-identical to the
registered versions; the pilot's decision rule differs only by a licence header
added before release. The full development history is archived and available to
editors and reviewers on request.

\paragraph{Deviation from the worst-case pre-registration.}\label{app:deviation}
The pre-registered rule for answering the wrong question misfired at long
lengths: all 21 of its hits, read by hand, work on the target problem, and fired
because the predicted number happened to equal one of the roughly 70 filler
answers in the prompt. In an exploratory, post-hoc reading of the misses,
B misread the far-back question at 16k in 8 problems and C0 in 3, one of them
word-for-word identical in both. This labelling was not pre-specified.

\section{Design inspiration}\label{app:godwit}

Table~\ref{tab:godwit} maps each component of \gei{} to the godwit mechanism
that suggested it, with the strength of the biological evidence. Only the
departure decision and pre-flight remodelling are measured in godwits; in-flight
organ loss is measured in a related shorebird, the great knot, whose fat and
protein consumption in non-stop flight \citet{pennycuick2003burning} computed
under the title ``Burning the engine''.

\begin{table}[ht]
\centering\small
\caption{Godwit mechanisms and the \gei{} components they suggested. Evidence:
\emph{direct}, measured in godwits; \emph{comparative}, measured in related
species; each row cites its primary study. Burning, irreversibility and the
restorable reload are exercised in the experiments; the leaner start, launch
check and fuel-mix switch are implemented as part of the formulation
(Section~\ref{sec:formulation}).}\label{tab:godwit}
\begin{tabularx}{\linewidth}{>{\raggedright\arraybackslash}X>{\raggedright\arraybackslash}p{0.27\linewidth}>{\raggedright\arraybackslash}X}
\toprule
Godwit mechanism & Evidence & \gei{} component \\
\midrule
Tissue drawn from organs in flight as the bird lightens & Comparative, great knots \citep{battley2000organ,pennycuick2003burning} & In-generation weight burning \\
No regrowth in flight & Not graded separately & Irreversibility, $c_{t+1}\subseteq c_t$ \\
Gut, liver and kidneys shrink before departure & Direct \citep{piersma1998guts} & Leaner starting configuration \\
Departure only when fuel and winds make the crossing feasible & Direct \citep{gill2005crossing,gill2014wind,conklin2011wind} & Launch check (go / no-go) \\
Digestive organs lose more than flight muscle & Comparative, great knots \citep{battley2000organ} & Burn order: trailing FFN neurons first, the nested prefix kept; layers that cannot be split held fixed \\
More protein burned when dehydrated & Comparative, thrushes \citep{gerson2011humidity} & Fuel-mix switch: burn weights or trim context, by binding constraint \\
Gut regrows after arrival, before refuelling & Comparative, red knots \citep{piersma1999refuel} & Restorable reload of the burned weights \\
\bottomrule
\end{tabularx}
\end{table}

\end{document}